%% file: main.tex
\pdfoutput=1
\documentclass[conference]{IEEEtran}
\usepackage[T1]{fontenc}
\usepackage{times}
\usepackage[numbers]{natbib}
\usepackage{amsmath,amssymb}
\usepackage{graphicx}
\usepackage{xcolor}
\usepackage{booktabs}
\usepackage{tabularx}
\usepackage[bookmarks=true,hidelinks]{hyperref}
\hypersetup{
  pdfauthor={Xiangyu Wen, Shikai Geng, Zhekai Duan, Ramana Rao Kompella, Gaowen Liu, Chris Xiaoxuan Lu},
  pdftitle={Can an Off-the-Shelf Robot Policy Guide Camera Placement?}
}
\newcommand{\policy}{\pi_{\theta}}
\newcommand{\tablenote}[1]{\par\smallskip\begin{minipage}{\columnwidth}\footnotesize #1\end{minipage}}
\IEEEoverridecommandlockouts
\makeatletter
\newcommand{\openingfigure}{%
  \begin{minipage}{\textwidth}
    \centering
    \includegraphics[width=0.91\linewidth]{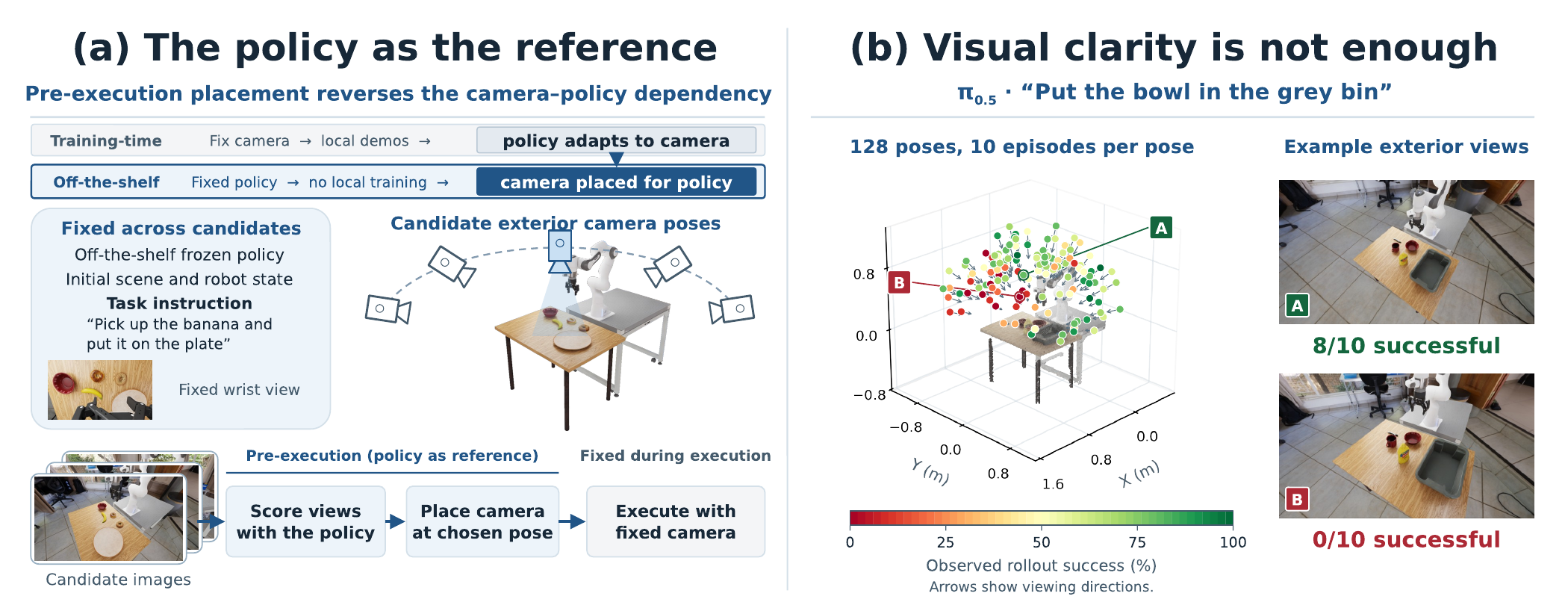}
    \def\@captype{figure}%
    \caption{(a) Off-the-shelf deployment reverses the camera--policy dependency: the fixed policy scores candidate views before execution, and the chosen camera stays fixed during rollout. (b) On bowl-in-bin with $\pi_{0.5}$, colour shows success in 10 episodes across 128 poses (arrows: viewing directions); nearby poses A and B yield 8/10 and 0/10.}
    \label{fig:pose-success}
  \end{minipage}\par\vspace{0.5em}%
}
\makeatother
\begin{document}
\title{Can an Off-the-Shelf Robot Policy\\Guide Camera Placement?}
\author{Xiangyu Wen$^{1}$, Shikai Geng$^{1}$, Zhekai Duan$^{1}$, Ramana Rao Kompella$^{2}$, Gaowen Liu$^{2}$, and Chris Xiaoxuan Lu$^{1}$\\[0.25em]
$^{1}$University College London \qquad $^{2}$Cisco}
\IEEEaftertitletext{\openingfigure}
\maketitle
\thispagestyle{empty}\pagestyle{empty}
\input{sections/00_abstract}
\IEEEpeerreviewmaketitle
\input{sections/01_introduction}
\input{sections/02_related_work}
\input{sections/07_sensitivity_method}
\input{sections/08_method_experiments}

\input{sections/05_deployment}
\input{sections/06_discussion}

\clearpage
\bibliographystyle{unsrtnat}
\bibliography{references}

\end{document}

%% file: sections/00_abstract.tex
\begin{abstract}
In conventional imitation learning, cameras are typically placed before collecting local demonstrations, and training on the collected data allows the policy to adapt to the selected views. Deploying an off-the-shelf robot policy reverses this order: the exterior camera must be placed for an already-trained policy. This raises a fundamental question: how can we identify suitable camera poses for a pretrained policy before execution, without costly or unsafe trial rollouts? In the same scene, changing only the checkpoint or task instruction can reverse which unobstructed exterior pose achieves higher success, showing that camera pose selection depends on both the policy and the task. We hypothesize that the deployed policy's own pre-execution response can identify suitable poses without training-side view references, and test this by examining how that response varies across candidate views in both predicted-action consistency and how those actions respond to the task objects across the exterior and wrist views through backpropagation. Across 30 simulated tasks and four checkpoints, selecting poses from this combined response improves mean closed-loop success by 6.3--11.1 percentage points over uniform placement and outperforms baseline choices based on visibility or task attention alone; on five real-world Franka tasks, the resulting placements reach 76\% success, compared with 44\% expected under uniform placement.
\end{abstract}

%% file: sections/01_introduction.tex
\section{Introduction}
When training a visuomotor policy from local demonstrations, cameras are mounted before the demonstrations are collected. For an off-the-shelf generalist policy \citep{black2025pi05,fang2026molmoact2,bfl2026fluxaction,dreamlabs2026dream1}, camera placement becomes a deployment decision: which exterior view will best support execution by the trained policy? We ask whether the deployed policy itself can serve as the reference to guide this choice before rollout (Fig.~\ref{fig:pose-success}a).

Execution success can vary sharply with exterior-camera pose, even among visually clear views. For $\pi_{0.5}$ on the task ``put the bowl in the grey bin'' (Fig.~\ref{fig:pose-success}b), rollout success spans from 0\% to 100\% across 128 upright poses aimed at the task centre. Two nearby views A and B both show the bowl and bin without occlusion, yet yield 8/10 and 0/10 successes, respectively. Visual clarity for a human does not guarantee that a view supports closed-loop execution.

The best pose also depends on the policy and the task. Define viewpoint utility as a policy's expected success on a task from a fixed initial scene and robot state. If this utility were a property of the view alone, then with the scene, robot state, and wrist view held fixed, every policy and task would rank exterior poses in the same order. They do not: changing only the checkpoint, or only the placement target, can reverse which of two exterior poses succeeds more often (c.f. Sec.~\ref{sec:discrete-selection}). Viewpoint utility is therefore policy- and task-relative rather than view-only. The same reversal affects benchmarking: moving only the evaluation camera can change which checkpoint appears stronger.

Prior work on camera adaptation and active perception still relies on external references or learned controllers: some methods reproduce a known training-camera configuration \citep{heo2026anycamvla}, recover a canonical training viewpoint \citep{park2026gsvla}, or match initial frames from target-task demonstrations \citep{yang2025mobipi}, while others train a separate active-view policy \citep{cho2026egoavflow,wu2026activewam,geng2026activealign}. Whereas reference-based methods ask how to reproduce a desirable view once training data specify it, an installer holding only a released checkpoint faces a preceding question: which view is desirable when no such reference is available? Zero-shot deployment often provides neither training images \citep{black2024pi0,black2025pi05}, camera calibrations \citep{geminiroboticsteam2025gr15}, task-matched demonstrations \citep{khazatsky2024droid}, nor an auxiliary selector, and testing candidate poses through trial rollouts is impractical when resets are costly or even a single failed execution is unsafe.

Since viewpoint utility is policy-relative, we hypothesize that the deployed policy's own pre-execution response can identify effective exterior poses without external view references or a separate learned selector. To test this, we query the policy before the robot moves: we sample its initial action predictions to measure motion consistency, and backpropagate from those actions to visual features to check whether they focus on the task objects (Fig.~\ref{fig:pumpkin-share}) and agree between the exterior and wrist views. We evaluate this pre-execution score across four checkpoints on 30 simulated tasks, continuous pose search over sparse 3D Gaussian Splatting (3DGS) reconstructions, and five real-world Franka tasks.

%% file: sections/02_related_work.tex
\section{Related Work}
\noindent\textit{Generalist visuomotor policies.}
Large-scale datasets \citep{khazatsky2024droid} have enabled generalist vision-language-action models (VLAs) \citep{black2024pi0,black2025pi05,geminiroboticsteam2025gr15,fang2026molmoact2} and world-action models (WAMs) \citep{bfl2026fluxaction,dreamlabs2026dream1} for zero-shot manipulation. Deployed with frozen weights and no local fine-tuning, their execution depends strongly on how deployment cameras match their learned visual representations.

\smallskip\noindent\textit{Viewpoint adaptation from training references.}
Several methods adapt observations to a frozen policy without fine-tuning it: AnyCamVLA \citep{heo2026anycamvla} synthesises a known training-camera configuration, GS-VLA \citep{park2026gsvla} recovers a canonical training viewpoint via Gaussian splatting, and Mobi-$\pi$ \citep{yang2025mobipi} moves a robot base to match initial frames from training demonstrations. These methods work well whenever a training camera pose or task demonstration anchors the target view.

\smallskip\noindent\textit{Learning active vision.}
A complementary line learns where to look: EgoAVFlow \citep{cho2026egoavflow} and ActiveWAM \citep{wu2026activewam} train camera controllers alongside manipulation, while ActiveAlign \citep{geng2026activealign} adapts policies to active-perception data. Here we keep off-the-shelf weights and companion cameras fixed, choosing one exterior pose from the policy's own response.

%% file: sections/07_sensitivity_method.tex
\section{Policy-Guided Camera-Pose Selection}\label{sec:selection-results}
Given a task instruction $\ell$, an initial robot state $x$, and fixed observations from any companion cameras (such as the wrist camera), a frozen generative policy predicts an action chunk $y=\policy(I(c),x,\ell;\xi)$ from candidate exterior view $I(c)$ at pose $c$ and sampling noise $\xi$. We score the exterior pose before execution, without trial rollouts or exterior-camera extrinsics, using object masks and model gradients to measure how the predicted motion responds to features on the task objects in the exterior and wrist views.

\subsection{Action-Conditioned Visual Sensitivity}
Gradient saliency describes how a scalar class score varies locally with an input image \citep{simonyan2014saliency}. For a visuomotor policy, local visual-to-action sensitivity is a Jacobian: let $z$ denote a predicted motion sequence for an action component (end-effector translation, rotation, or gripper actuation), and $F(p)$ the visual feature vector at spatial location $p$. Holding sampling noise $\xi$ fixed at the initial observation, a small perturbation $\delta F(p)$ induces $\delta z \approx J(p)\,\delta F(p)$, where $J(p)=\partial z/\partial F(p)$ measures how locally responsive the planned reach, wrist orientation, or gripper sequence is to features at $p$. Rather than a causal physical intervention, this feature-space derivative offers a tractable local proxy for which regions influence the initial prediction.

Probing this Jacobian along a fixed unit direction $q$ in motion-sequence space connects directional sensitivity directly to backpropagation:
\begin{equation}
 q^\top\delta z \;\approx\; q^\top J(p)\,\delta F(p)
 = \bigl\langle \nabla_{F(p)}\langle q,z\rangle,\,\delta F(p)\bigr\rangle .
 \label{eq:action-backprop}
\end{equation}
One backward pass of $\langle q,z\rangle$ yields $J(p)^\top q=\nabla_{F(p)}\langle q,z\rangle$ at every $p$, giving spatial attribution maps within each view and signed channel responses comparable in shared feature space.

\begin{figure}[!b]
\centering\includegraphics[width=0.92\columnwidth]{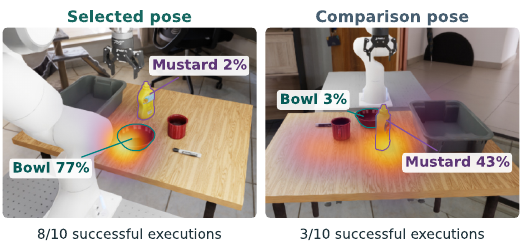}
\caption{Action sensitivity on ``put the bowl in the grey bin'' ($\pi_{0.5}$-FedAvg, Sec.~\ref{sec:experiments}). Heatmaps show exterior-camera sensitivity and object shares; our score selected the left pose, while the comparison pose ranked 119th of 128.}
\label{fig:pumpkin-share}
\end{figure}

\begin{figure*}[!t]
\centering\includegraphics[width=0.93\textwidth]{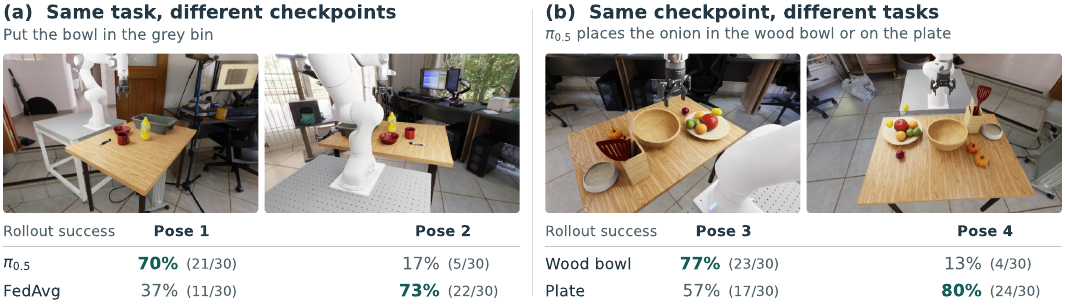}
\caption{The pose with higher rollout success changes with the checkpoint (a) and the placement target (b). Counts show successes out of 30 paired trials.}
\label{fig:crossover}
\end{figure*}
\subsection{Task Grounding and Cross-View Alignment}
\noindent\textit{Task grounding.} Successful manipulation couples visual geometry to the policy's planned motions around the instructed target and destination rather than distractors or background. In Fig.~\ref{fig:pumpkin-share}, both views show the bowl, grey bin, and distractor objects clearly, yet sensitivity concentrates on the target bowl in the selected pose and shifts onto the mustard bottle in the low-ranked pose.

Within each view, we sum the squared gradient norm $\lVert \nabla_{F(p)}\langle q,z\rangle \rVert^2$ over each object's masked region, divide by the square root of its mask area, and normalise across scene objects to obtain each object's relative sensitivity share. Although the wrist image is fixed at the initial state, an unhelpful exterior view can shift the policy's joint representation away from the task objects across streams. Combining the exterior and wrist task-object shares via their geometric mean and averaging over sampled predictions defines the task-grounding score $R(c)$, favouring poses where task objects account for a large share of local action sensitivity in both views.

\smallskip\noindent\textit{Cross-view alignment.} Whereas $R(c)$ measures \emph{where} visual sensitivity concentrates, gradient magnitude discards sign, yet reversing the sign of $\nabla_{F(p)}\langle q,z\rangle$ reverses how a local feature perturbation shifts $\langle q,z\rangle$ (Eq.~\ref{eq:action-backprop}). Because $\policy$ fuses the camera streams jointly, an unfamiliar or foreshortened exterior perspective can produce opposing signed feature responses between the exterior and wrist pathways even when both place non-zero gradient norm on the target.

Within each view, spatially averaging $\nabla_{F(p)}\langle q,z\rangle$ removes where objects project in the image while retaining each channel's net signed sensitivity along $q$. Concatenating these view-averaged responses across sampled queries for each action component, we compute $\tfrac12(1 + \cos(\cdot,\cdot))$ between the exterior and wrist vectors and take their geometric mean to define cross-view alignment $A(c)$, which approaches $1$ when shared visual channels shift actions in consistent directions across both views and drops when they oppose.

\subsection{Sampling Stability and the Pose Score}
Each Jacobian above linearises $\policy$ around sampled action chunks $y(\xi)$: under a decisive view, repeated draws across $\xi$ cluster around a coherent motion, whereas under an occluded or ambiguous perspective they can fan out across distinct modes, making local tangents unreliable. Conversely, low dispersion alone is scene-agnostic, as repeated predictions can cluster tightly around an inactive hold or a distractor reach. We use end-effector and gripper readouts to identify visual evidence for reaching, orienting the hand, and grasping. Holding the images, instruction, and robot state fixed while varying $\xi$, we measure how consistently the policy commands the robot from a given view by summing the unbiased sample variances of the decoded joint and gripper commands $y_{t,d}$ over the action horizon, using each channel's native scale:
\begin{equation}
 D(c) = \sum_{t,d}\widehat{\mathrm{Var}}(y_{t,d}\mid c) .
 \label{eq:dispersion}
\end{equation}
Ranking by $1/D(c)$ alone provides a minimal forward-only score (applicable even to black-box action APIs without gradients or masks), whereas with open weights, rather than claiming one optimal formula, we weight $R(c)A(c)$ by $1/D(c)$ in a simple unweighted ratio to test what visual-feature derivatives add:
\begin{equation}
 s(c) = \frac{R(c)\,A(c)}{D(c)} ,
 \label{eq:variance}
\end{equation}
from which we select the highest-scoring candidate pose.

\subsection{Continuous Pose Search from Sparse Views}\label{sec:continuous-method}
Discrete selection via Eq.~\ref{eq:variance} assumes the candidate set already covers a strong view, yet capturing over a hundred poses before execution is impractical, and a sparse scan of roughly a dozen views can miss localised high-success regions (Fig.~\ref{fig:pose-success}b). Because 3DGS \citep{kerbl2023gaussians} is differentiable not only with respect to scene parameters during reconstruction, but also with respect to the camera pose itself \citep{matsuki2024monogs}, pre-execution placement is not restricted to discrete ranking. At each camera pose, we render the exterior RGB image $\hat I_e(c)$ and soft object masks $\hat M_e(c)$ from the labelled 3D Gaussians, keeping the wrist view fixed. We backpropagate through both rendered outputs, including how the frozen policy's action-to-feature gradients change with the exterior image:
\begin{equation}
 \nabla_c s
 = \left(\frac{\partial \hat I_e}{\partial c}\right)^{\!\top}
   \nabla_{\hat I_e} s
 + \left(\frac{\partial \hat M_e}{\partial c}\right)^{\!\top}
   \nabla_{\hat M_e} s .
 \label{eq:render-search}
\end{equation}
Because $s$ is non-convex, we apply multi-start gradient ascent from diverse upright poses in the reconstruction to select one deployment pose.

%% file: sections/08_method_experiments.tex
\section{Experiments}\label{sec:experiments}
\subsection{Simulated Benchmark Setup}
\noindent\textit{Models and checkpoints.} We evaluate four DROID-trained checkpoints across two generalist families. Within the $\pi_{0.5}$ VLA family \citep{black2025pi05}, we pair the standard checkpoint ($\pi_{0.5}$) with a parallel federated-averaging checkpoint ($\pi_{0.5}$-FedAvg \citep{decentvla2026}); both receive one exterior image and a wrist image. Within the FLUX~3 Action WAM family \citep{bfl2026fluxaction}, we pair the four-step Base checkpoint with the one-step step-distilled checkpoint (FLUX-SD) in BF16; both receive left and right exterior images plus a wrist image, and we select the left exterior pose with the right camera fixed. Pairing checkpoints that share an architecture, camera interface, and training domain tests whether viewpoint utility and selection signals depend on the learned weights.

\smallskip\noindent\textit{Tasks and protocol.} We test on 30 single-stage pick-and-place tasks in RoboLab \citep{yang2026robolab}, isolating initial camera selection from multi-stage error accumulation. Each task provides 128 upright candidate poses directed at the task centre ($0.8$--$1.25$\,m radius, $15$--$70^\circ$ elevation, full azimuth). Object-based selectors use simulator instance masks for controlled comparison (SAM-based masks on real images are evaluated in Sec.~\ref{sec:physical}). Selected poses are evaluated for ten episodes per task (reusing compatible completed rollouts), random placement evaluates 30 sampled poses with one episode each, and we report equal-weighted mean success across the 30 tasks. All intervals denote 95\% bootstrap confidence intervals, clustered by scene across tasks.

\smallskip\noindent\textit{Score implementation.} Gradients are taken at the shared visual representations feeding each policy trunk: image-encoder prefix embeddings for $\pi_{0.5}$/FedAvg, and shared video-VAE conditioning latents for FLUX (comparing the left exterior and wrist pathways). At each pose, 30 forward draws of the policy's native joint and gripper commands estimate action dispersion directly in native action space (Eq.~\ref{eq:dispersion}). For grounding and cross-view alignment, we backpropagate fixed random probe directions through three sampled trajectories. Scoring one candidate pose for $\pi_{0.5}$ takes $\sim$1.05\,s on a single RTX PRO 6000 Max-Q GPU.

\subsection{Camera Selection Rules}
\noindent\textit{Baselines.} \emph{Random placement} chooses uniformly among the 128 upright poses aimed at the task centre. \emph{Maximum object visibility} uses the same instance masks as our score and maximises the geometric mean of visible pixel fractions for the pickup object and destination (or the pickup fraction alone when no destination is specified), penalising views that occlude either object. \emph{Task attention} ranks poses by the policy's forward attention to the task objects.

\smallskip\noindent\textit{With DROID corpus references.} Two baselines test whether corpus-level training references suffice without task-matched demonstrations: \emph{DROID pose density (KDE)} ranks candidates by camera-pose density fitted to slot-matched DROID exterior calibrations in the robot-base frame, while \emph{Mobi-$\pi$-style DINO matching} adapts Mobi-$\pi$ \citep{yang2025mobipi} by ranking views via DINO patch similarity to a shared DROID exterior-frame bank filtered for pickup-object visibility.

\smallskip\noindent\textit{Policy score and ablations.} Alongside the full score $RA/D$ (Eq.~\ref{eq:variance}), we isolate each term by ranking poses with inverse dispersion ($1/D$, from the same 30 draws), forward task attention over dispersion ($\mathrm{Att}/D$), grounding or alignment over dispersion ($R/D$, $A/D$), and sensitivity alone ($RA$).

\input{tables/method_main}
\begin{figure}[!b]
\centering\includegraphics[width=0.88\columnwidth]{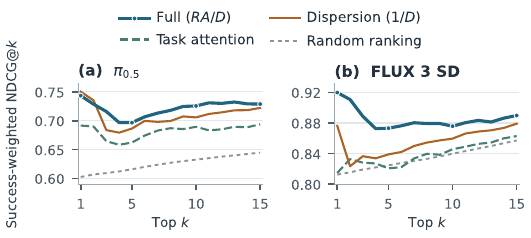}
\caption{Pose ranking by observed execution success ($\mathrm{NDCG}@k$). Within each task and checkpoint, all selectors rank the same evaluated pose subset; task NDCG is weighted by mean success on that subset so task-wise normalisation does not give low-success tasks disproportionate influence.}
\label{fig:ranking}
\end{figure}
\subsection{Execution after Discrete Selection}\label{sec:discrete-selection}
\noindent\textit{Policy- and task-relative reversals.} Before testing selection rules, we verify whether a static view-only ordering can describe execution utility at fixed geometry. With scene, state, instruction, and wrist view fixed, $\pi_{0.5}$ favours Pose~1 by $53.3$ $[30.0,73.3]$\,pp, while FedAvg favours Pose~2 by $36.7$ $[13.3,60.0]$\,pp (Fig.~\ref{fig:crossover}a). For benchmarking, this reversal means that comparing checkpoints from a single arbitrary exterior camera can confound policy capability with camera compatibility. Changing only the placement target under fixed $\pi_{0.5}$ likewise reverses preference: placing the onion in the wood bowl favours Pose~3 by $63.3$ $[43.3,83.3]$\,pp, while placing it on the plate favours Pose~4 by $23.3$ $[3.3,43.3]$\,pp (Fig.~\ref{fig:crossover}b).

\smallskip\noindent\textit{Pre-execution placement across checkpoints.} Selecting the exterior pose with our full score improves mean closed-loop success over uniform placement on every checkpoint (Table~\ref{tab:offline}): $+9.2$ $[4.0, 14.3]$, $+6.3$ $[0.0, 12.3]$, $+10.6$ $[4.0, 17.0]$, and $+11.1$ $[4.2, 18.1]$\,pp on $\pi_{0.5}$, $\pi_{0.5}$-FedAvg, FLUX-SD, and FLUX Base. It likewise outperforms object visibility, forward task attention, and cross-task DROID matching on all four checkpoints. Comparing paired checkpoints highlights policy dependence: despite identical scenes, poses, architecture, and DROID prior, our full score exceeds the prior on FLUX-SD yet trails it on FLUX Base.

\smallskip\noindent\textit{Policy-specific transfer.} Poses selected by one policy do not transfer freely to another. Across 30 tasks, mean success at the executing policy's own selected pose exceeds that at the other family's choice by $7.3$ $[1.0,14.7]$\,pp for FLUX-SD (54.3\% vs.\ 47.0\%) and $3.3$ $[-6.1,12.1]$\,pp for $\pi_{0.5}$ (40.3\% vs.\ 37.0\%); the within-family gain for $\pi_{0.5}$/FedAvg is $1.3$\,pp. On \emph{canned food in bin}, own vs.\ borrowed poses yield 4/10 vs.\ 1/10 for $\pi_{0.5}$ and 8/10 vs.\ 4/10 for FLUX-SD.

\smallskip\noindent\textit{Same-scene task swaps.} Even with the scene and policy fixed, the best pose depends on the instructed task. Across 12 dual-task configurations in six shared scenes, $\pi_{0.5}$ succeeds in 55/120 rollouts at each task's own selected pose versus 41/120 after swapping poses within each scene ($+11.7$ $[3.3,21.7]$\,pp; five of six scenes improve). At fixed object roles, swapping words changes 11/12 selections, with a $9.2$ $[-5.0,24.2]$\,pp gain for the current instruction.

\smallskip\noindent\textit{Ablations and ranking.} The ablations separate forward confidence from action-conditioned gradients. Dispersion alone matches our full score on $\pi_{0.5}$ but drops to random-level success on $\pi_{0.5}$-FedAvg, where samples cluster around unproductive actions. Replacing the gradient terms with forward attention trails our full score on every checkpoint and degrades dispersion alone on $\pi_{0.5}$ and FLUX-SD, and neither grounding nor cross-view alignment alone matches the full score on any checkpoint. By $\mathrm{NDCG}@k$ \citep{jarvelin2002cumulated}, the full score also leads dispersion alone from $k=3$ to $15$ on $\pi_{0.5}$ ($0.726$ vs.\ $0.706$ at $k=10$) and across all 15 cutoffs on FLUX-SD (Fig.~\ref{fig:ranking}).

%% file: tables/method_main.tex
\begin{table}[t]
\centering
\caption{Execution after camera selection}\label{tab:offline}
\small
\setlength{\tabcolsep}{4pt}
\renewcommand{\arraystretch}{1.04}
\begin{tabularx}{\columnwidth}{@{}>{\raggedright\arraybackslash}Xrrrr@{}}
\toprule
Selection rule & $\pi_{0.5}$ & \shortstack{$\pi_{0.5}$-\\FedAvg} & \shortstack{FLUX 3\\SD} & \shortstack{FLUX 3\\Base}\\
\midrule
\multicolumn{5}{@{}l}{\textit{Baselines}}\\
Random placement & 31.1 & 23.0 & 43.8 & 42.9\\
Maximum object visibility & 26.7 & 21.3 & 40.3 & 45.7\\
Task attention & 38.3 & 28.3 & 47.0 & 49.0\\
\midrule
\multicolumn{5}{@{}l}{\textit{Policy-guided placement (reference-free)}}\\
Action dispersion ($1/D$) & \textbf{41.3} & 23.3 & 50.3 & 51.3\\
With gradients ($RA/D$) & 40.3 & \textbf{29.3} & \textbf{54.3} & \textbf{54.0}\\
\midrule
\multicolumn{5}{@{}l}{\textit{Component ablations}}\\
Attention / disp. ($\mathrm{Att}/D$) & 38.3 & 25.3 & 47.0 & 51.7\\
Grounding / disp. ($R/D$) & 38.3 & 27.0 & 52.0 & 49.7\\
Alignment / disp. ($A/D$) & 39.3 & 26.3 & 48.3 & 49.7\\
Sensitivity-only ($RA$) & 34.3 & 25.3 & 47.7 & 46.3\\
\midrule
\multicolumn{5}{@{}l}{\textit{With external DROID corpus references}}\\
DROID pose density (KDE) & 36.3 & 29.3 & 53.3 & 57.3\\
Mobi-$\pi$-style DINO matching & 22.0 & 17.0 & 41.7 & 45.3\\
\bottomrule
\end{tabularx}
\tablenote{Mean success (\%) over 30 RoboLab tasks (128 upright, task-centred poses per task). Selected poses receive ten episodes per task; random placement evaluates 30 poses with one episode each. Bold marks the best reference-free selector per checkpoint. Dispersion $D$ uses 30 action samples (Eq.~\ref{eq:dispersion}).}
\end{table}

%% file: sections/05_deployment.tex
\subsection{Continuous Search from a Sparse Scan}\label{sec:deployment}
\begin{figure}[t]
\centering\includegraphics[width=0.88\columnwidth]{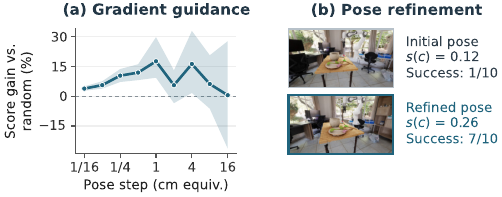}
\caption{Continuous pose search on $\pi_{0.5}$. (a)~Local gradient gain along $\nabla_c s$ (Eq.~\ref{eq:render-search}) over matched random steps (96 poses, 12 tasks; 95\% CIs). (b)~3DGS refinement on \emph{pink spoon in pot} ($26$\,cm, $12^\circ$), raising success from 1/10 (best capture 3/10) to 7/10.}
\label{fig:search-direction}
\end{figure}
To verify that the end-to-end gradient $\nabla_c s$ (Eq.~\ref{eq:render-search}) provides a valid local ascent direction on this non-convex landscape, we test perturbations across 96 poses on 12 $\pi_{0.5}$ tasks. Gradient steps beat matched-size random steps up to $1$\,cm equivalent scale before local linearisation breaks down (Fig.~\ref{fig:search-direction}a), motivating small-step multi-start optimisation.

Continuous search recovers dense-selection performance from 15 sparse captures. Across all 30 tasks, direct selection among 15 RGB-D captures with our full score achieves 93/300 (31.0\%) matched-seed native success, whereas searching novel views in the foreground 3DGS reconstruction reaches 121/300 (40.3\%, Fig.~\ref{fig:search-direction}b). As Fig.~\ref{fig:search-direction}b illustrates, continuous refinement moves the camera from a weak capture into a nearby actionable region, matching 128-view discrete selection.

\subsection{Physical Robot Evaluation}\label{sec:physical}
\begin{figure}[t]
\centering
\includegraphics[width=0.91\columnwidth]{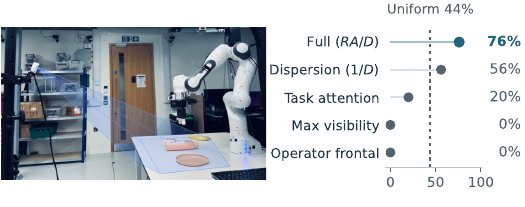}
\caption{Physical $\pi_{0.5}$-DROID evaluation. Left: Franka workspace with wrist and exterior cameras. Right: execution success (\%) across 25 rollouts per rule; the dashed line gives expected success under uniform placement (44\%).}
\label{fig:physical-setup}
\end{figure}

We test zero-shot $\pi_{0.5}$-DROID on a physical Franka workspace with a fixed wrist camera and an uncalibrated stand-mounted exterior RGB camera (Fig.~\ref{fig:physical-setup}, left). Across five cluttered tabletop tasks (\emph{banana to plate}, \emph{tape to keyboard}, \emph{bottle to plate}, \emph{blue cup to keyboard}, and \emph{purple cup inside blue cup}), the exterior camera visits seven viewpoints around the table with five closed-loop rollouts per pose from matched initial states (175 rollouts). We query Grounded SAM \citep{ren2024groundedsam} for each scene object on full-resolution images; in clutter, 31/700 masks (4.4\%: 8 empty, 23 poorly localised) needed manual SAM point prompts \citep{kirillov2023sam}. Each task spans 0/5 to 5/5.

Policy-guided selection transfers cleanly to hardware (Fig.~\ref{fig:physical-setup}, right). An unobstructed operator-selected frontal view fell outside the DROID training-camera distribution and yielded 0\% success, while visibility and forward attention stayed at or below 20\%. By contrast, dispersion alone improved over uniform placement (44\%), and our full score reached 76\% (19/25). Without that training prior, a view clear to a human installer can still fall outside the policy's support.

%% file: sections/06_discussion.tex
\section{Discussion and Future Work}\label{sec:discussion}
Our results support the hypothesis that an off-the-shelf policy's pre-execution response identifies effective camera poses for closed-loop execution without training-side view references. Trajectory dispersion alone captures much of this gain on well-conditioned policies, whereas adding task grounding and cross-view alignment preserves reliability under coherent but unproductive motions. This also clarifies benchmarking: a shared camera measures one installation, whereas per-checkpoint selection measures post-installation performance; reporting camera choice keeps comparisons clear.

Our current evaluation focuses on single-stage manipulation with a fixed exterior view scored before execution. Looking ahead, two directions will broaden deployment scope: \textbf{(i)~Physical task-switching:} extending our shared-scene task-swap test to the physical Franka workspace to test whether a pose transfers across tasks in the same scene or whether re-selecting with our full score yields paired gains. \textbf{(ii)~Multi-stage manipulation:} testing when one pre-execution pose suffices across sequential sub-goals versus re-scoring at sub-goal transitions to switch views and account for post-contact dynamics.